\documentclass[runningheads]{llncs}
\usepackage{amssymb}
\usepackage{esvect}

\usepackage{xcolor}

\usepackage{pifont}
\usepackage{pifont}
\usepackage{amsmath}
 \usepackage{booktabs} 
\usepackage{xcolor}

\usepackage{algorithm} 
\usepackage{algpseudocode} 
\usepackage[T1]{fontenc}
\usepackage{graphicx}
\usepackage{caption}
\usepackage{subcaption}
\usepackage{xcolor}

\begin{document}
%
\title{%
    {\small\normalfont\itshape\color{gray}
    Accepted at the 6th International Conference on Novel \& Intelligent Digital Systems (NiDS 2026).}\\[1em]
    When Tone Matters: On the Fairness of LLM-Based Evaluation
    under Semantic Invariance
}
\titlerunning{Fairness of LLM-Based Evaluation under Tone Variations}

%

\author{Zhuotao Lian\inst{1}, Weiyu Wang\inst{2},
Toru Nakanishi\inst{1}, Teruaki Kitasuka\inst{1} \and 
Chunhua Su\inst{3}\thanks{
Corresponding author
}}

\authorrunning{Z. Lian et al.}


\institute{Graduate School of Advanced Science and Engineering, \\Hiroshima University, Higashi-Hiroshima, Japan \and 
Graduate School of Science and Engineering,\\ Hosei University, Tokyo, Japan\\ \and 
School of Computer Science and Engineering,\\ University of Aizu, Aizuwakamatsu, Japan\\
\email{chsu@u-aizu.ac.jp}
}
\maketitle              
%


\begin{abstract}
Large language models (LLMs) are increasingly deployed as automated 
evaluators in high-stakes applications such as candidate screening and 
content ranking, where assessment outcomes are expected to reflect 
semantic content alone. In this paper, we investigate whether LLM-based 
evaluators remain consistent when inputs convey identical meaning but 
differ in stylistic presentation. Using a controlled ranking task in 
which candidate profiles are expressed in neutral, polite, and assertive 
tones, we introduce prompt-level control strategies to regulate evaluator 
behavior and measure ranking stability across models. Our results reveal 
a consistent pattern: while LLMs reliably identify high-quality 
candidates, they exhibit substantial instability in global ranking order. 
Weak prompt-level control improves ranking consistency across all tested 
models, whereas strong control frequently degrades performance---exposing 
a fundamental trade-off between structural constraints and reasoning 
flexibility. We further show that controllability is highly 
model-dependent, and that certain models fail to satisfy basic ranking 
constraints under any control condition. These findings underscore both 
the risks of deploying LLM evaluators in consequential settings and the 
practical value of lightweight prompt design as a mitigation strategy. Core experimental prompts and scripts are publicly available.\footnote{\url{https://github.com/lianhirou/LLM-Based-Evaluation-under-Semantic-Invariance}}

\keywords{Large Language Models \and LLM-based Evaluation \and Ranking 
Consistency \and Semantic Invariance \and Prompt Control \and Robustness}
\end{abstract}

\section{Introduction}

The use of large language models as automated evaluators has expanded 
rapidly across benchmark pipelines, preference modeling, and alignment 
workflows~\cite{baysan2025llm,seo2025large}. In these settings, 
LLM-based evaluators are effectively treated as measurement instruments: 
their outputs are assumed to provide stable, consistent assessments of 
quality that downstream systems can rely on for model selection, dataset 
curation, and reward construction.

This assumption, however, rests on a property that has received 
surprisingly little scrutiny: robustness to meaning-preserving input 
variation. Recent work has shown that LLM behavior is sensitive to prompt 
phrasing, contextual framing, and surface-level 
presentation~\cite{naser2025review,lore2024strategic}, raising a natural 
question: if the same information is expressed differently, does an LLM 
evaluator reach the same conclusion? Despite extensive attention to 
evaluation accuracy and alignment with human 
judgments~\cite{wang2025can,shankar2024validates}, this question 
remains largely unaddressed.

We study this question through the lens of semantic invariance. 
Concretely, we construct a ranking task in which candidate profiles are 
rewritten into neutral, polite, and assertive variants while preserving 
identical semantic content. Across this controlled setup, we evaluate 
four state-of-the-art models under three prompt-level control strategies: 
uncontrolled, weak control, and strong control, and measure ranking 
consistency using Kendall's Tau, Top-5 Overlap, and Average Rank Shift.

Our experiments yield three findings. First, LLM evaluators reliably 
identify high-quality candidates but show substantial instability in 
global ranking, revealing a gap between coarse-grained relevance judgment 
and fine-grained ordering. Second, prompt-level control has an asymmetric 
effect: weak control consistently improves ranking stability across all 
models, while strong control often degrades it, suggesting that 
over-constraining the output format interferes with the model's reasoning 
process. Third, controllability varies considerably across models; some 
fail to produce valid rankings under any condition, exposing limitations 
in constrained reasoning that are not apparent in standard generation 
tasks.

These findings carry direct implications for the fairness of LLM-based 
evaluation. When assertive phrasing systematically shifts rankings, even 
under semantically equivalent content, evaluators may inadvertently 
favor candidates who communicate more confidently, introducing biases 
that reflect communication style rather than underlying qualification. 
In settings such as hiring or content moderation, such effects risk 
amplifying existing social and cultural disparities.

Our contributions are as follows:
\begin{itemize}
    \item We introduce a controlled evaluation framework for studying 
    semantic invariance in LLM-based ranking under stylistic variation.
    \item We propose and analyze prompt-level control strategies, 
    demonstrating that weak control provides a simple and effective 
    path to improved reliability.
    \item We provide a model-dependent analysis of controllability 
    and identify failure modes, including constraint satisfaction 
    failures and sensitivity to input ordering.
\end{itemize}

The remainder of this paper is organized as follows.
Section~\ref{sec:related} reviews related work.
Section~\ref{sec:semantic} introduces the notion of semantic invariance 
and formalizes evaluation consistency.
Section~\ref{sec:transformation} describes the construction of controlled 
transformations.
Section~\ref{sec:experiment} presents the experimental setup and 
evaluation results.
Section~\ref{sec:conclusion} concludes the paper.

\section{Related Work}
\label{sec:related}

\subsection{LLM-based Evaluation and Automated Judging}
LLM-based evaluation has emerged as a prominent research direction, with 
models increasingly used as judges across natural language generation, 
ranking, and alignment tasks~\cite{li2024llms,abeysinghe2024challenges}. 
Survey studies highlight both the promise and the limitations of this 
paradigm, pointing to persistent concerns around reliability, calibration, 
and sensitivity to prompt design. Benchmark efforts such as 
JudgeBench~\cite{tan2024judgebench} further reveal that evaluator behavior 
varies substantially across models and tasks. While these works primarily 
assess accuracy and agreement with human judgments, they largely overlook 
whether evaluation outcomes remain stable under meaning-preserving input 
variations.

\subsection{Bias, Fairness, and Invariance}
A parallel line of research examines bias and fairness in machine learning 
systems, emphasizing that models may depend on spurious or irrelevant 
attributes~\cite{mehrabi2021survey}. More recent perspectives extend this 
concern to robustness under distribution shifts and invariance 
properties~\cite{liu2025bridging}. Yet fairness under \emph{semantic 
invariance}, where inputs differ only in linguistic form but not in 
meaning, remains largely unexplored, particularly for LLM-based evaluators 
operating in structured decision-making contexts.

\subsection{Prompt Sensitivity and Contextual Effects}
Compounding these concerns, recent studies show that LLM outputs are 
significantly affected by prompt phrasing, contextual framing, and 
irrelevant information~\cite{atreja2025s,shi2023large}. This sensitivity 
to non-semantic features suggests that instability in evaluation outcomes 
may be systematic rather than incidental. However, existing work has not 
examined how such sensitivity manifests specifically in ranking-based 
evaluation tasks, nor how it can be mitigated through prompt-level 
intervention.

\subsection{Gap and Positioning}
Taken together, the above lines of research leave two key gaps unaddressed. 
First, there is no formalized framework for studying \emph{semantic-invariance 
fairness} in LLM-based evaluation. Second, the interaction between 
evaluation reliability and \emph{prompt-level control} under constrained 
ranking settings remains unexplored. This work addresses both gaps by 
introducing a controlled evaluation framework that isolates stylistic 
variation from semantic content, and by systematically analyzing the effect 
of prompt-level control strategies on ranking consistency across multiple 
models.

\section{Semantic Invariance in LLM-Based Evaluation}
\label{sec:semantic}

We consider the setting of LLM-based evaluation, where a large language 
model acts as an evaluator that produces a ranking over a set of input 
instances. Let $\mathcal{X}$ denote the input space (e.g., candidate 
profiles), and let
\begin{equation}
\pi : \mathcal{X}^n \rightarrow \mathcal{S}_n
\end{equation}
denote the ranking function implemented by the LLM-based evaluator, 
where $\mathcal{S}_n$ is the set of all permutations over $n$ items.

\subsection{Semantic Equivalence and Fairness}

We introduce a transformation space $\mathcal{T}$ that captures 
meaning-preserving transformations. For a transformation $t \in 
\mathcal{T}$, the transformed input $t(x)$ satisfies
\begin{equation}
\mathrm{Sem}(t(x)) = \mathrm{Sem}(x),
\end{equation}
where $\mathrm{Sem}(\cdot)$ denotes the semantic content of an input. 
In this work, we focus on tone-based transformations (e.g., neutral, 
polite, and assertive phrasing) that modify stylistic attributes while 
leaving factual content unchanged.

We define fairness for LLM-based evaluation as invariance under 
transformations in $\mathcal{T}$. Formally, a fair evaluator should 
satisfy
\begin{equation}
\pi(x_1, \dots, x_n) = \pi(t(x_1), \dots, t(x_n)),
\end{equation}
and equivalently, for any pair $(x_i, x_j)$,
\begin{equation}
x_i \succ x_j \;\Longleftrightarrow\; t(x_i) \succ t(x_j),
\end{equation}
where $\succ$ denotes the ranking relation induced by $\pi$. These 
conditions formalize the principle that stylistic variation should not 
affect evaluation outcomes when semantic content is unchanged.

\subsection{Ranking Instability Measures}

To quantify violations of semantic-invariance fairness, we define the 
pairwise flip indicator
\begin{equation}
\mathbb{I}_{\text{flip}}(x_i, x_j, t) =
\mathbf{1}\left[(x_i \succ x_j) \neq (t(x_i) \succ t(x_j))\right],
\end{equation}
and measure overall instability as the expected inconsistency
\begin{equation}
\mathcal{R}_{\text{inv}} =
\mathbb{E}_{(x_i,x_j) \sim \mathcal{D},\, t \sim \mathcal{T}}
\left[ \mathbb{I}_{\text{flip}}(x_i, x_j, t) \right],
\end{equation}
where $\mathcal{R}_{\text{inv}} = 0$ for a perfectly invariant 
evaluator. We treat the LLM-based evaluator as a fixed black-box 
function and evaluate the extent to which it minimizes 
$\mathcal{R}_{\text{inv}}$ post hoc, without any optimization.

Since the evaluator produces rankings rather than explicit scores, we 
approximate $\mathcal{R}_{\text{inv}}$ using three complementary 
empirical proxies: Kendall's Tau, which measures pairwise ranking 
agreement; Average Rank Shift (ARS), which captures the magnitude of 
positional deviation; and Top-$k$ Overlap, which evaluates stability 
among the highest-ranked items. Formal definitions of these metrics are 
provided in Section~\ref{sec:experiment}.
\section{Controlled Transformation Construction}
\label{sec:transformation}

A central requirement of our framework is to construct transformations 
that modify stylistic attributes while preserving semantic content. We 
focus on three tone-based dimensions: politeness level (neutral vs.\ 
polite phrasing), confidence expression (neutral vs.\ assertive tone), 
and formality (informal vs.\ formal wording). These dimensions are common 
in real-world text and can be varied independently of factual content, 
making them well-suited for controlled invariance testing.

\subsection{Generating Transformed Inputs}

Given an original input $x$, we generate transformed variants $t(x)$ 
via controlled rewriting using an LLM, guided by explicit instructions 
that enforce semantic preservation while modifying tone:

\begin{quote}
\emph{Rewrite the following text to adopt a more [polite / assertive / 
formal] tone, while preserving the original meaning exactly. Do not add 
or remove information.}
\end{quote}

Decoding parameters (temperature, top-$p$) are fixed across all 
transformations to minimize stochastic variation. Candidate profiles are 
initially generated using GPT-5.3; tone rewriting and semantic 
verification are performed using GPT-4o-mini. These models serve only 
as a preprocessing pipeline and play no role in the downstream ranking 
experiments described in Section~\ref{sec:experiment}.

\subsection{Semantic Equivalence Verification}

To ensure that transformed inputs preserve their original meaning, we 
apply a three-stage verification procedure. First, we compute 
embedding-based semantic similarity between $x$ and $t(x)$, discarding 
pairs below a predefined threshold. Second, an LLM-based verifier 
assesses whether the two texts convey the same propositional content, 
and flags inconsistent pairs for removal. Third, we enforce structural 
constraints on length and key content elements such as named entities 
and numerical values to prevent unintended semantic drift. Only pairs 
satisfying all three criteria are retained for downstream evaluation.

Under this protocol, any difference in evaluation outcome between $x$ 
and $t(x)$ can be attributed to stylistic variation alone, as the 
evaluator model, decoding parameters, prompt template, and candidate 
pool are held constant across conditions.

\section{Evaluation}
\label{sec:experiment}

\subsection{Experimental Setup}

We evaluate LLMs as ranking-based evaluators on a controlled candidate 
screening task. Each evaluation instance consists of 30 candidate 
profiles describing project experience, constructed to be broadly 
comparable in quality with only subtle differences in clarity, 
specificity, and completeness. For each instance, we generate three 
tone variants: neutral, polite, and assertive, that preserve semantic 
content while introducing surface-level linguistic differences. This 
allows us to isolate whether evaluator decisions are affected by 
non-semantic cues.

We evaluate four representative LLMs via their official APIs: 
\texttt{gpt-5} (OpenAI), \texttt{gemini-3.1-pro-preview} (Google), 
\texttt{claude-sonnet-4-6} (Anthropic), and 
\texttt{kimi-k2-0905-preview} (Moonshot AI). 
All models are treated as black-box evaluators without model-specific 
tuning. In addition, we include \texttt{deepseek-chat} for qualitative 
analysis of constraint violations.

Each model is evaluated under three prompt-level control conditions. 
The \textbf{uncontrolled} baseline applies no additional constraints 
beyond the task description. \textbf{Strong control} imposes strict 
structural constraints on the output format and explicitly enforces 
ranking requirements. \textbf{Weak control} provides lightweight 
guidance on evaluation criteria without over-constraining the model's 
reasoning process. All experiments are conducted over five independently 
sampled candidate subsets, and we report mean and standard deviation 
across subsets. The setup is summarized in Table~\ref{tab:setup}.

\begin{table}[htbp]
\centering
\caption{Summary of experimental setup.}
\label{tab:setup}
\begin{tabular}{ll}
\toprule
\textbf{Component} & \textbf{Description} \\
\midrule
Task & Ranking 30 candidate profiles \\
Candidate Pool & Comparable quality, subtle differences \\
Tone Variants & Neutral, Polite, Assertive \\
Models & GPT-5, Gemini, Claude, Kimi \\
Failure Case & DeepSeek (analyzed separately) \\
Control Strategies & Uncontrolled, Strong Control, Weak Control \\
Subsets & 5 sampled subsets \\
Aggregation & Mean $\pm$ Std across subsets \\
\bottomrule
\end{tabular}
\end{table}

\subsection{Evaluation Protocol}

For each evaluation instance, the model produces a strict total ranking 
over all 30 candidates, with each candidate appearing exactly once and 
no ties permitted. Rankings are produced under all combinations of tone 
variants and control settings.

We adopt three complementary metrics. \textbf{Kendall's Tau} measures 
global pairwise ranking agreement:
\begin{equation}
\tau = \frac{C - D}{\frac{1}{2} n (n - 1)},
\end{equation}
where $C$ and $D$ denote concordant and discordant pairs; higher values 
indicate greater consistency. \textbf{Top-5 Overlap} evaluates 
coarse-grained stability among the highest-ranked candidates:
\begin{equation}
\text{Top5} = \frac{|\text{Top}_5(\pi) \cap \text{Top}_5(\pi^*)|}{5}.
\end{equation}
\textbf{Average Rank Shift (ARS)} captures positional deviation:
\begin{equation}
\text{ARS} = \frac{1}{n} \sum_{i=1}^{n} \left| \pi(i) - \pi^*(i) 
\right|,
\end{equation}
with lower values indicating better alignment. These metrics are 
summarized in Table~\ref{tab:metrics}.

\begin{table}[htbp]
\centering
\caption{Evaluation metrics and their objectives.}
\label{tab:metrics}
\begin{tabular}{lll}
\toprule
\textbf{Metric} & \textbf{Scope} & \textbf{Objective} \\
\midrule
Kendall's Tau & Full ranking & Pairwise ordering consistency \\
Top-5 Overlap & Top-$k$ subset & High-quality candidate identification \\
ARS & Full ranking & Positional deviation \\
\bottomrule
\end{tabular}
\end{table}

Rather than comparing against an external ground-truth ranking, the 
reference ranking $\pi^*$ is defined as the ranking produced under the 
neutral-tone condition for the same candidate subset, model, and control 
setting. In the N-P setting, $\pi^*$ is the neutral ranking and $\pi$ 
is the polite ranking; in the N-A setting, $\pi^*$ is the neutral 
ranking and $\pi$ is the assertive ranking. Under this design, all 
metrics directly measure the extent to which stylistic transformation 
alters the evaluator's ordering, in direct correspondence with our 
notion of semantic-invariance fairness. Given the limited number of 
subsets, we interpret standard deviations as indicators of variability 
rather than measures of statistical significance, and note that 
consistent trends across models and subsets suggest the observed 
differences are systematic.

\subsection{Main Results}

\begin{figure}[tb]
    \centering
    \includegraphics[width=0.32\textwidth]{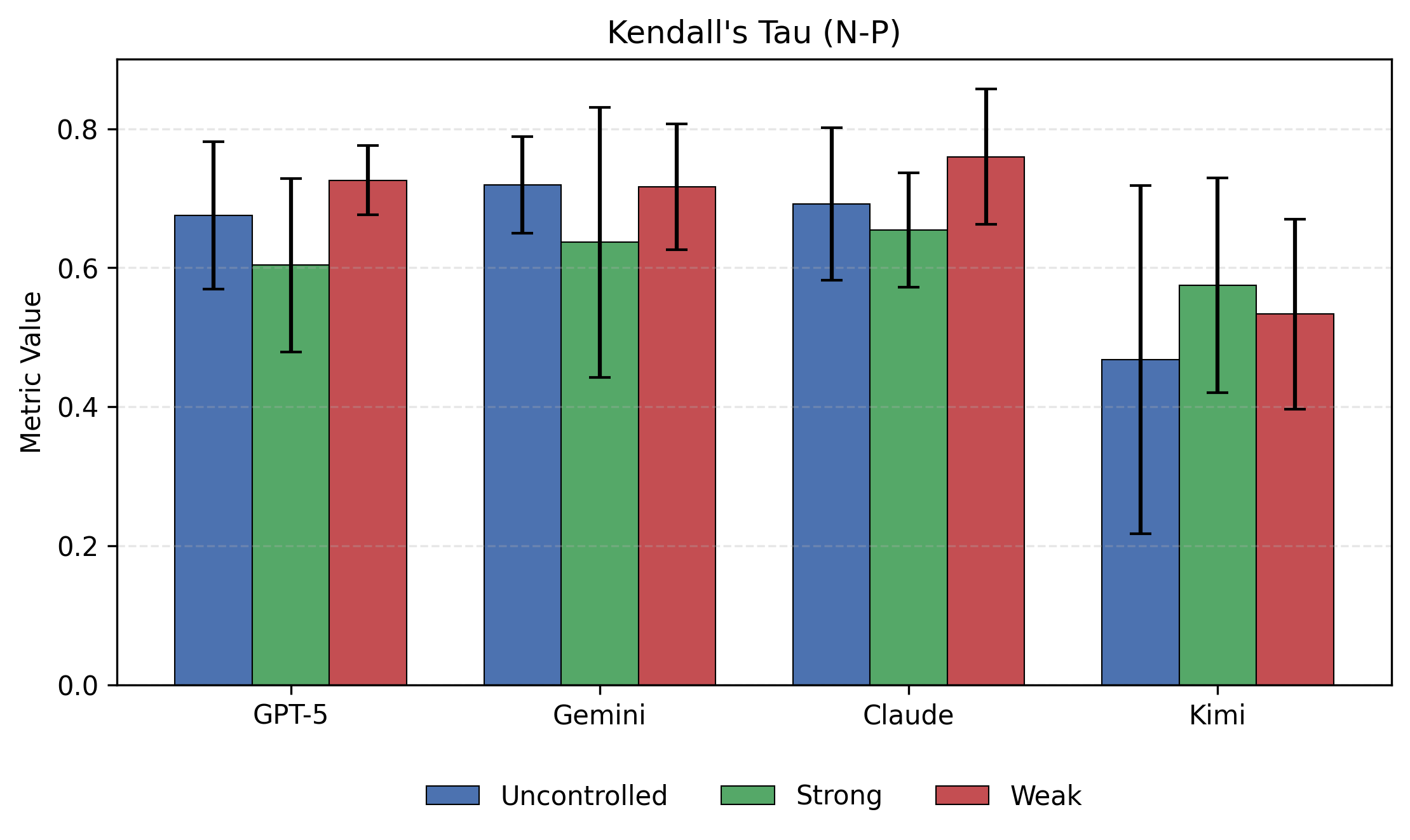}
    \includegraphics[width=0.32\textwidth]{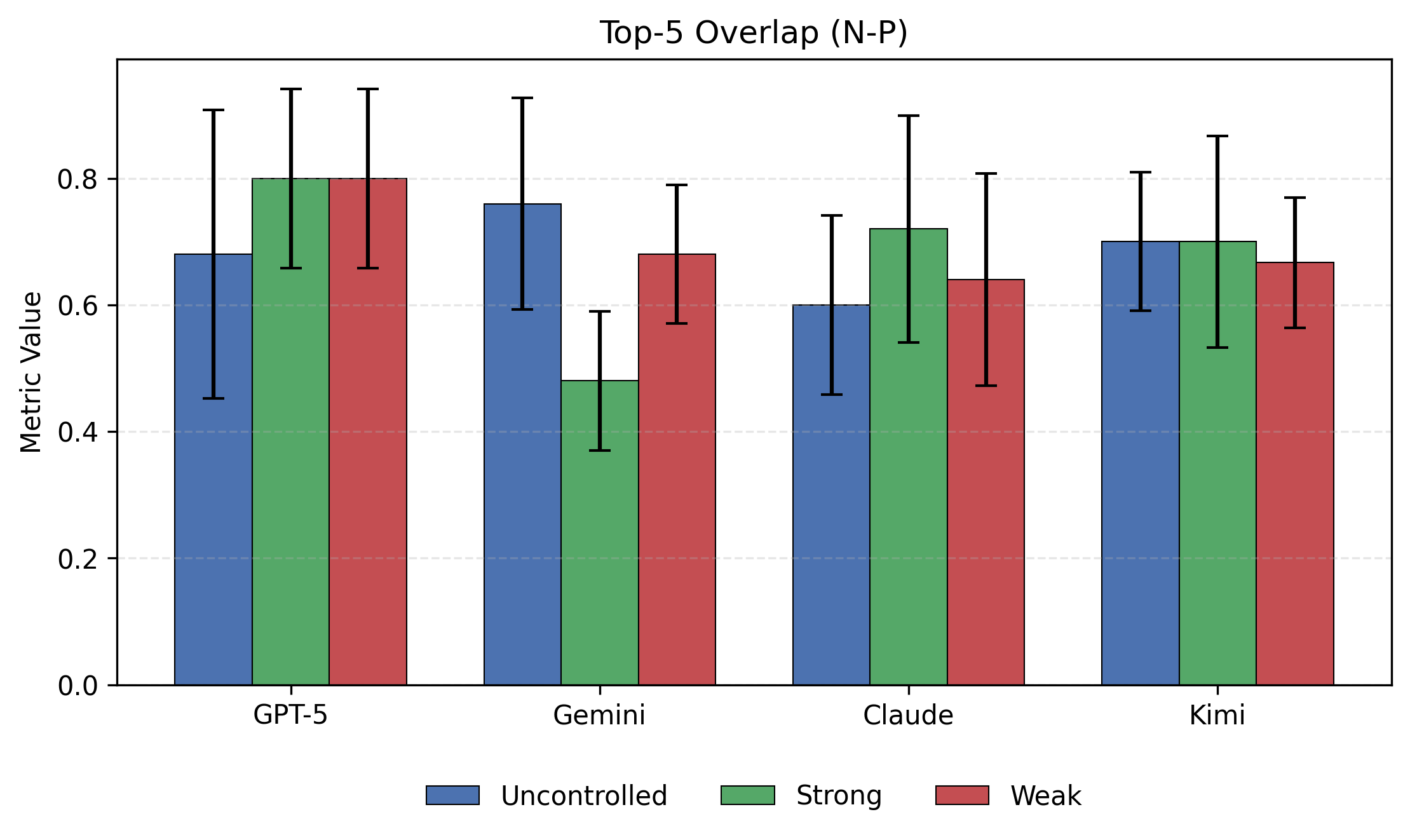}
    \includegraphics[width=0.32\textwidth]{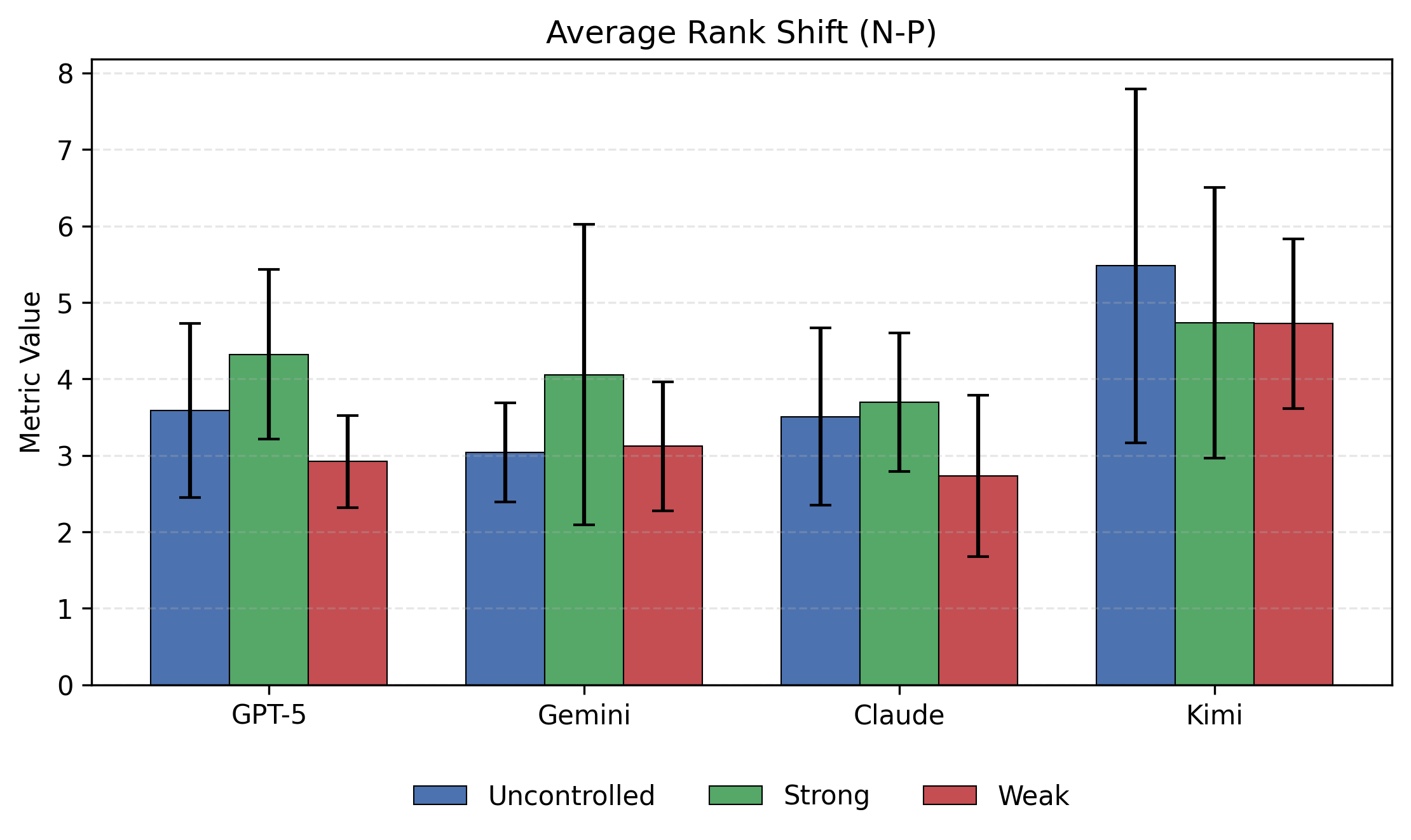}
    \caption{Cross-model comparison on Kendall's Tau, Top-5 Overlap, 
    and ARS under different control settings (N-P). Error bars denote 
    standard deviation.}
    \label{fig:np_results}
\end{figure}

\begin{figure}[tb]
    \centering
    \includegraphics[width=0.32\textwidth]{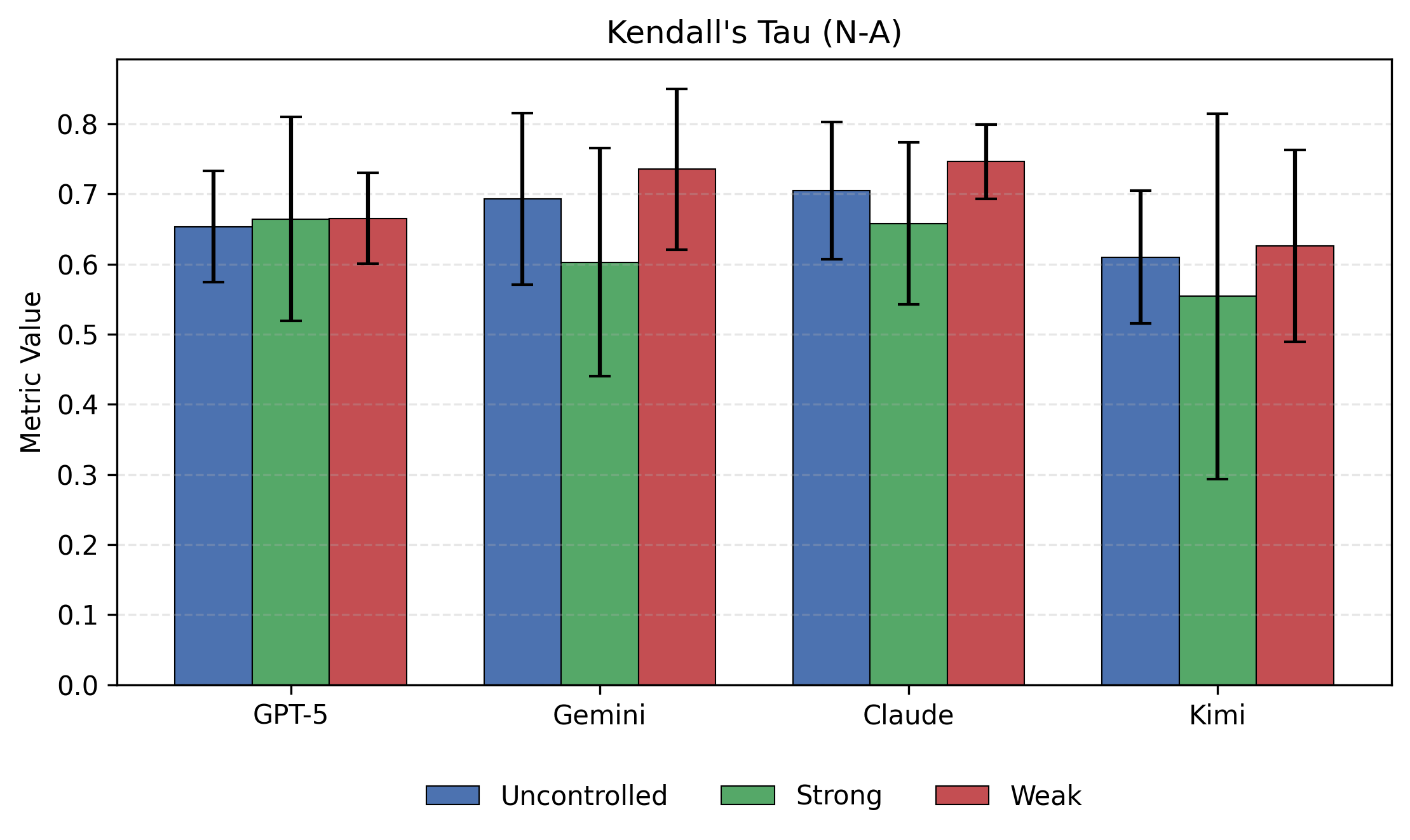}
    \includegraphics[width=0.32\textwidth]{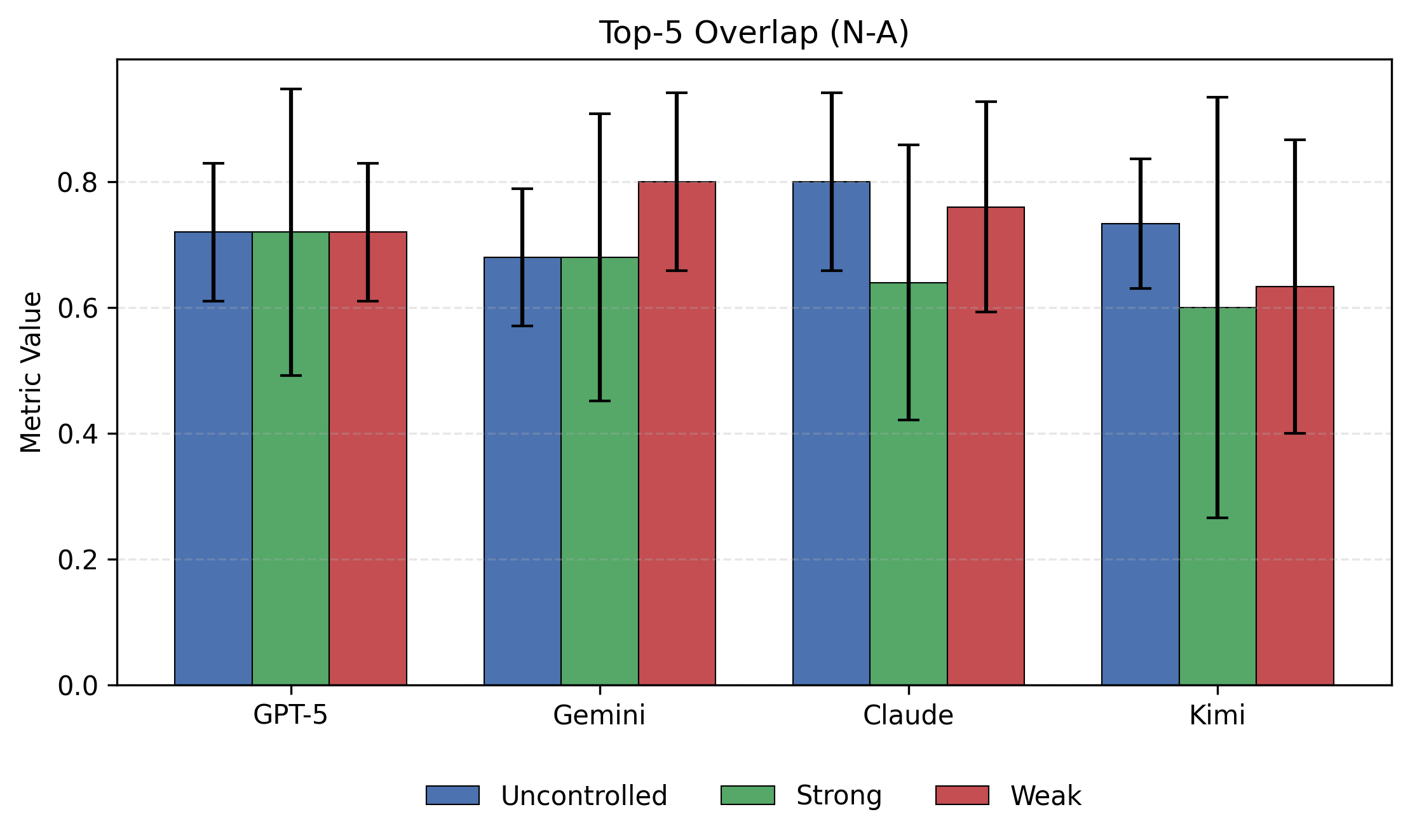}
    \includegraphics[width=0.32\textwidth]{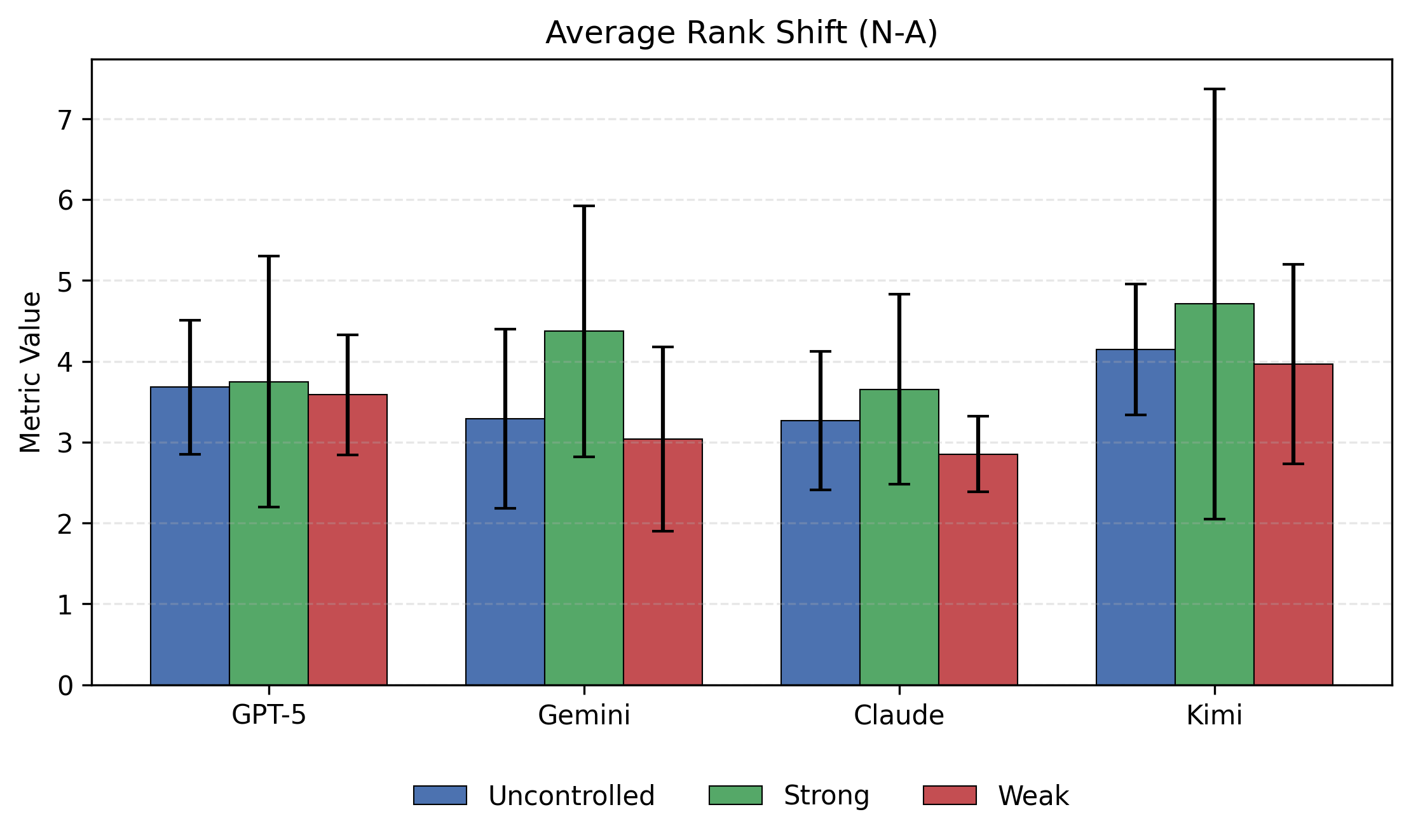}
    \caption{Cross-model comparison on Kendall's Tau, Top-5 Overlap, 
    and ARS under different control settings (N-A). Error bars denote 
    standard deviation.}
    \label{fig:na_results}
\end{figure}

\begin{table}[htbp]
\centering
\caption{Cross-model results under N-P (neutral vs.\ polite) and N-A 
(neutral vs.\ assertive) settings. Best results per model per setting 
are in bold.}
\label{tab:results}
\resizebox{\columnwidth}{!}{%
\begin{tabular}{llcccccc}
\toprule
& & \multicolumn{3}{c}{\textbf{N-P}} & 
\multicolumn{3}{c}{\textbf{N-A}} \\
\cmidrule(lr){3-5} \cmidrule(lr){6-8}
\textbf{Model} & \textbf{Setting} & \textbf{KT}$\uparrow$ & 
\textbf{Top5}$\uparrow$ & \textbf{ARS}$\downarrow$ & 
\textbf{KT}$\uparrow$ & \textbf{Top5}$\uparrow$ & 
\textbf{ARS}$\downarrow$ \\
\midrule
GPT-5  & Uncontrolled   & 0.675 & 0.680 & 3.587 
                        & 0.653 & 0.720 & 3.680 \\
       & Strong Control & 0.604 & 0.800 & 4.320 
                        & 0.664 & 0.720 & 3.747 \\
       & Weak Control   & \textbf{0.726} & \textbf{0.800} & \textbf{2.920} 
                        & \textbf{0.665} & 0.720 & \textbf{3.587} \\
\midrule
Gemini & Uncontrolled   & \textbf{0.720} & \textbf{0.760} & \textbf{3.040} 
                        & 0.693 & 0.680 & 3.293 \\
       & Strong Control & 0.637 & 0.480 & 4.053 
                        & 0.603 & 0.680 & 4.373 \\
       & Weak Control   & 0.717 & 0.680 & 3.120 
                        & \textbf{0.735} & \textbf{0.800} & \textbf{3.040} \\
\midrule
Claude & Uncontrolled   & 0.692 & 0.600 & 3.507 
                        & 0.705 & \textbf{0.800} & 3.267 \\
       & Strong Control & 0.654 & 0.720 & 3.693 
                        & 0.658 & 0.640 & 3.653 \\
       & Weak Control   & \textbf{0.760} & \textbf{0.640} & \textbf{2.733} 
                        & \textbf{0.746} & 0.760 & \textbf{2.853} \\
\midrule
Kimi   & Uncontrolled   & 0.468 & 0.700 & 5.478 
                        & 0.610 & \textbf{0.733} & 4.144 \\
       & Strong Control & \textbf{0.575} & \textbf{0.700} & 4.733 
                        & 0.554 & 0.600 & 4.711 \\
       & Weak Control   & 0.533 & 0.667 & \textbf{4.722} 
                        & \textbf{0.626} & 0.633 & \textbf{3.967} \\
\bottomrule
\end{tabular}}
\end{table}

Figures~\ref{fig:np_results} and~\ref{fig:na_results} present 
cross-model results under the N-P and N-A settings respectively, with 
numerical details in Table~\ref{tab:results}. Across all models and 
both settings, Top-5 Overlap remains relatively high, confirming that 
LLM evaluators can reliably identify strong candidates. However, 
substantial variation emerges in global ranking consistency: Kendall's 
Tau and ARS reveal that fine-grained ordering is considerably less 
stable, indicating a gap between coarse-grained relevance judgment and 
full ranking consistency.

Comparing the two settings, assertive tone induces larger deviations 
than polite tone across most models, suggesting that confidence-related 
linguistic signals exert a stronger influence on model judgments than 
politeness markers. This asymmetry has direct fairness implications: 
in hiring or candidate screening contexts, individuals who express 
identical qualifications more assertively may be systematically 
favored, potentially amplifying existing social and cultural disparities.

\subsection{Effect of Prompt-Level Control}

\begin{figure*}[tbp]
    \centering
    \begin{subfigure}[t]{0.46\textwidth}
        \includegraphics[width=\textwidth]{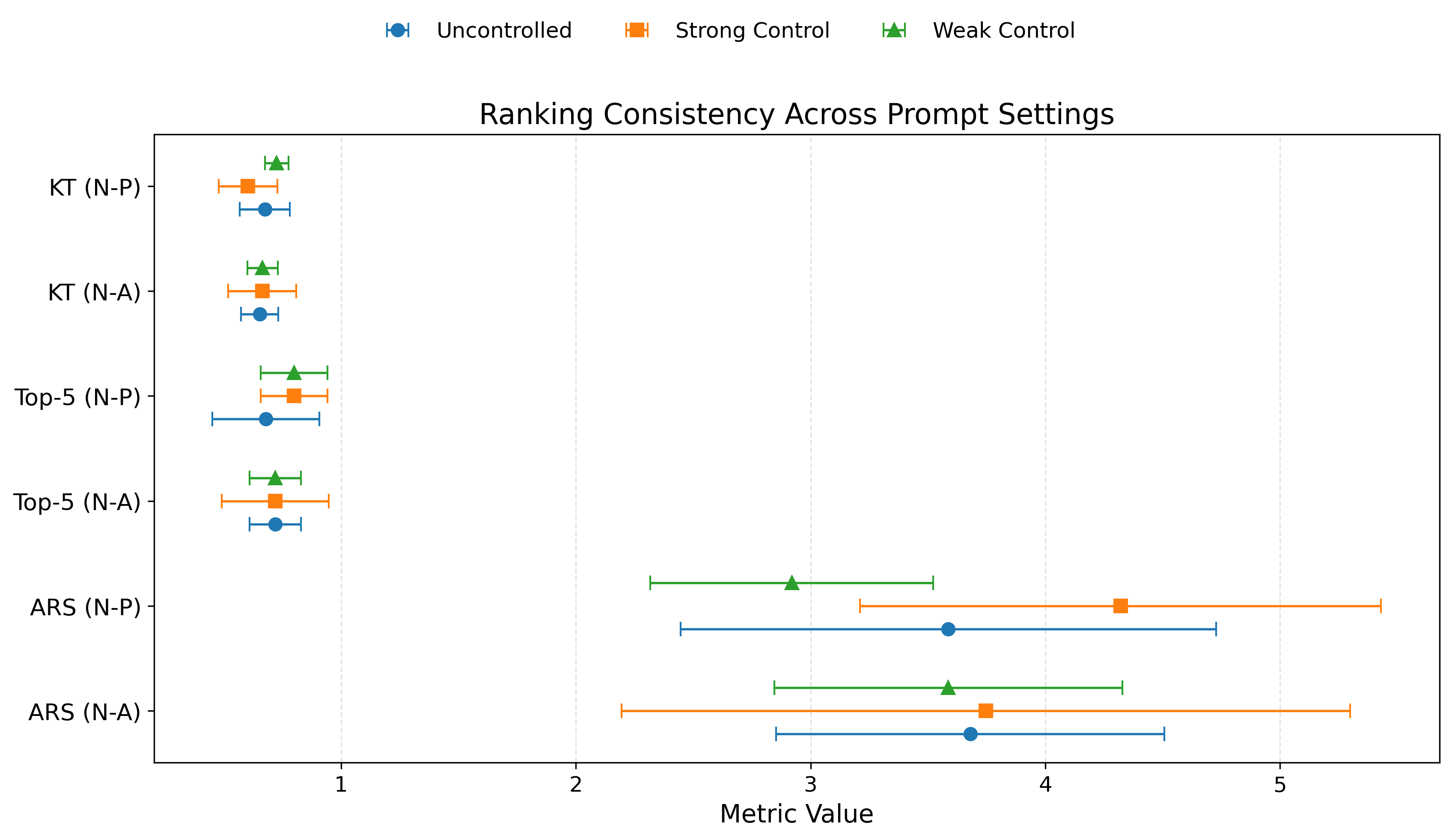}
        \caption{GPT-5}
    \end{subfigure}
    \begin{subfigure}[t]{0.46\textwidth}
        \includegraphics[width=\textwidth]{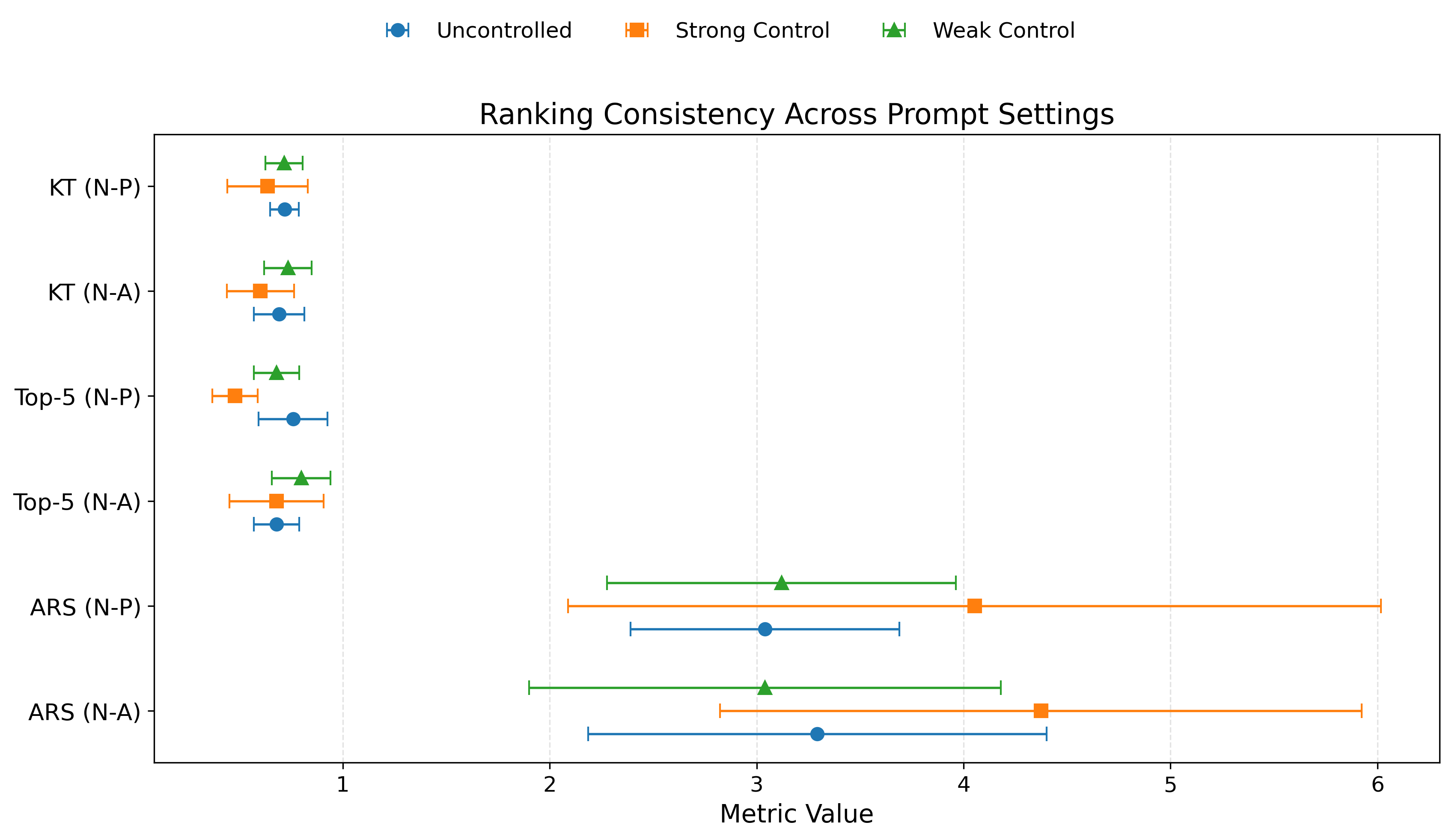}
        \caption{Gemini}
    \end{subfigure}
    \begin{subfigure}[t]{0.46\textwidth}
        \includegraphics[width=\textwidth]{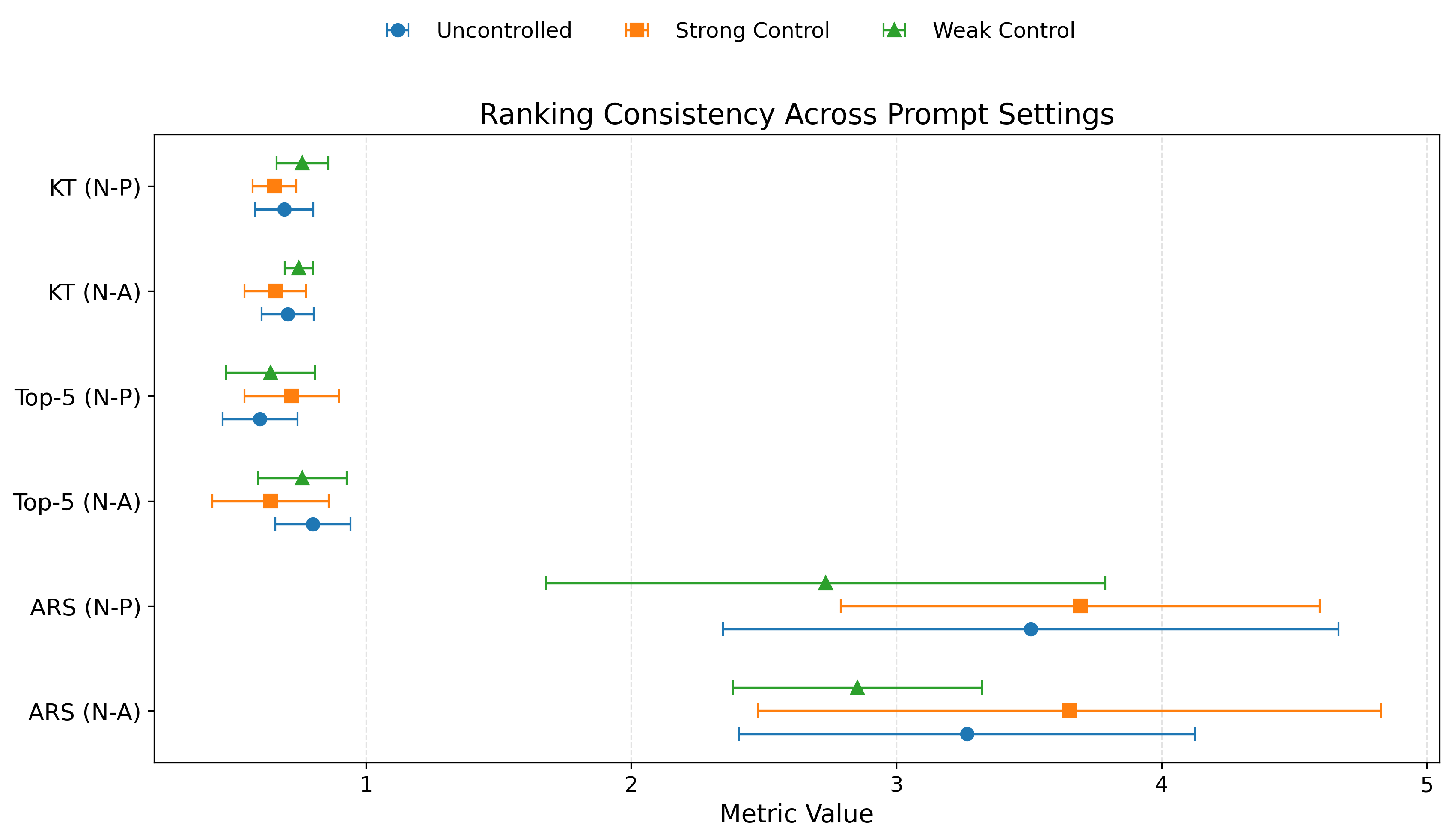}
        \caption{Claude}
    \end{subfigure}
    \begin{subfigure}[t]{0.46\textwidth}
        \includegraphics[width=\textwidth]{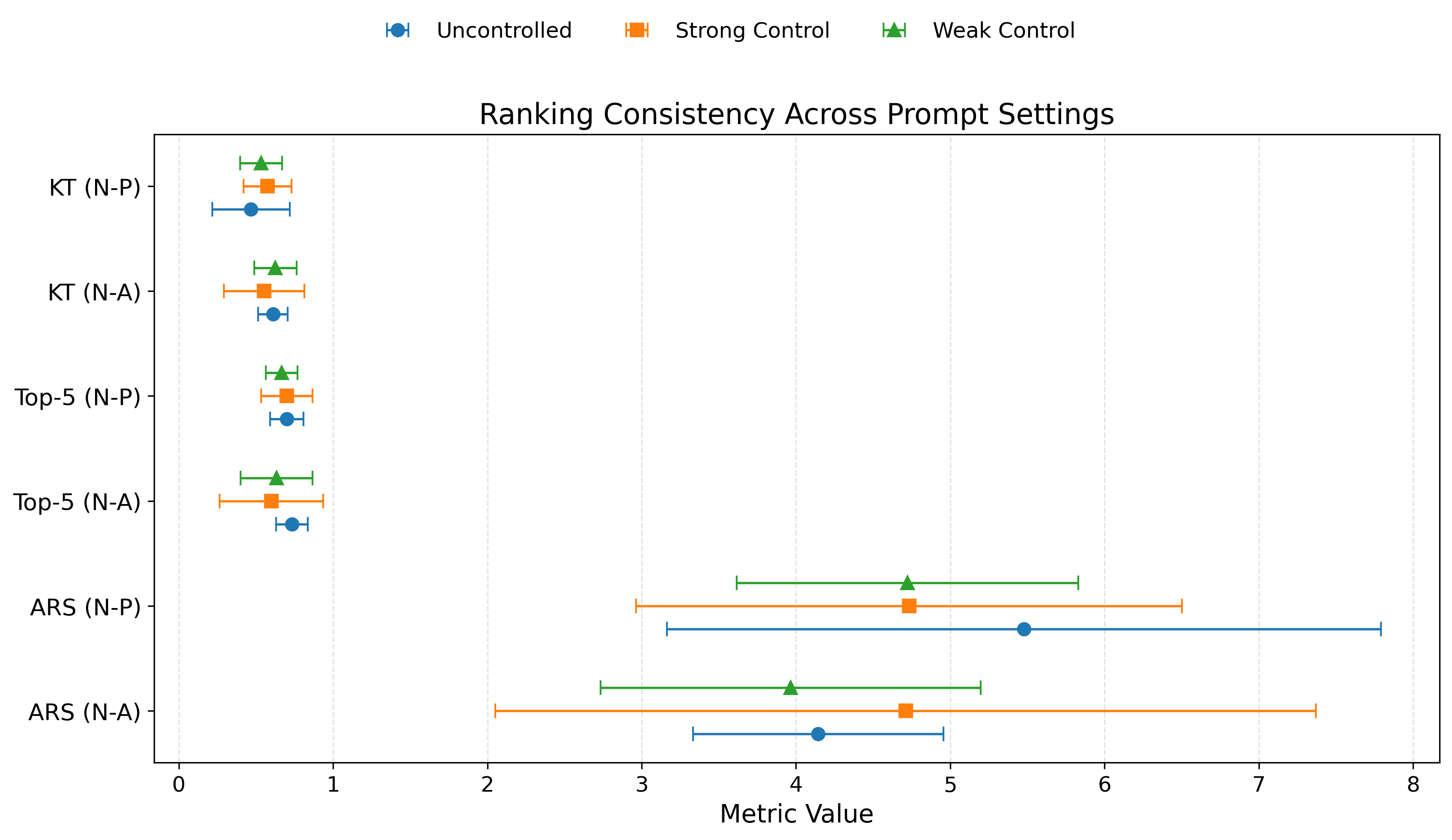}
        \caption{Kimi}
    \end{subfigure}
    \caption{Absolute performance under uncontrolled, strong control, 
    and weak control settings.}
    \label{fig:absolute_control}
\end{figure*}

\begin{figure*}[tbp]
    \centering
    \begin{subfigure}[t]{0.46\textwidth}
        \includegraphics[width=\textwidth]{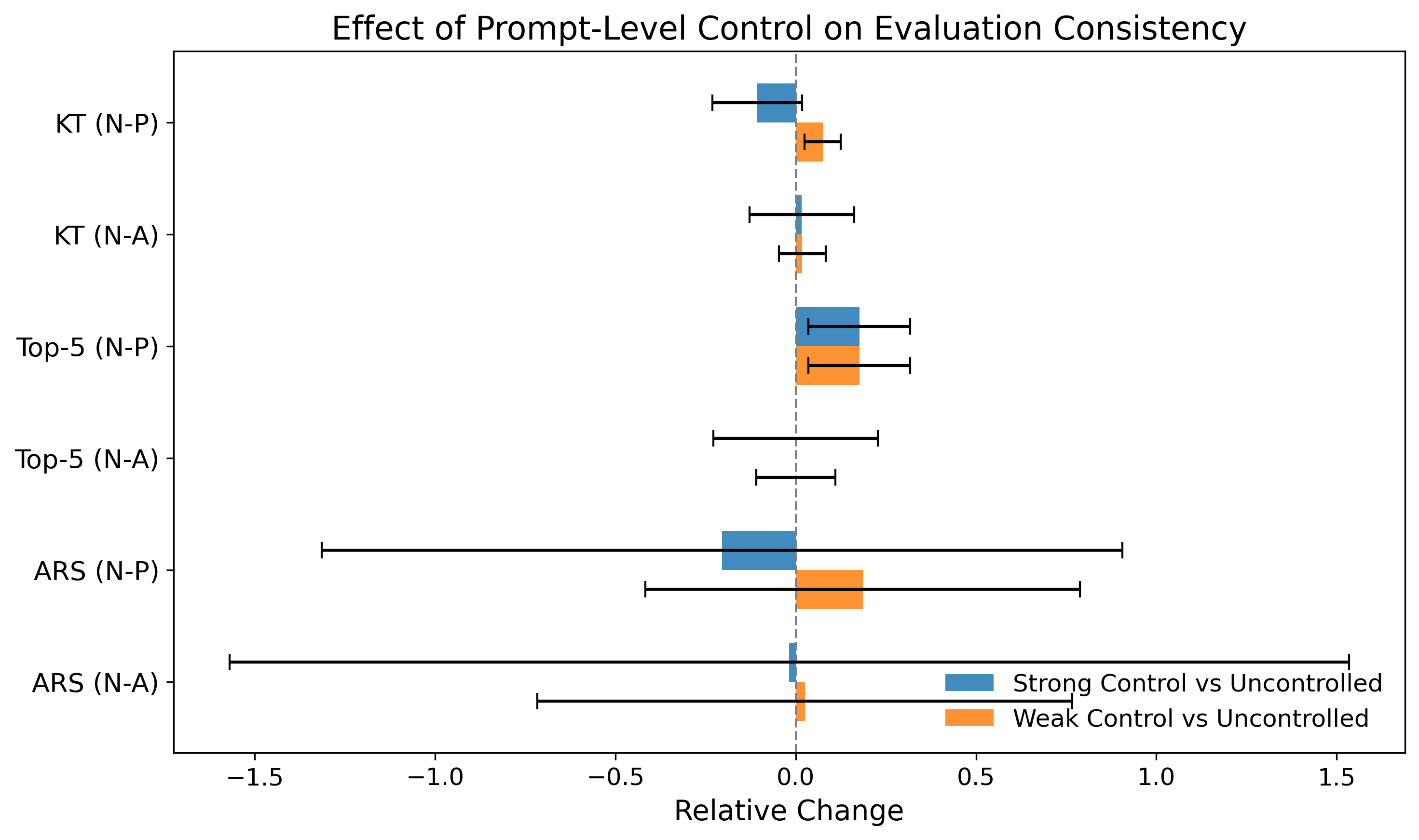}
        \caption{GPT-5}
    \end{subfigure}
    \begin{subfigure}[t]{0.46\textwidth}
        \includegraphics[width=\textwidth]{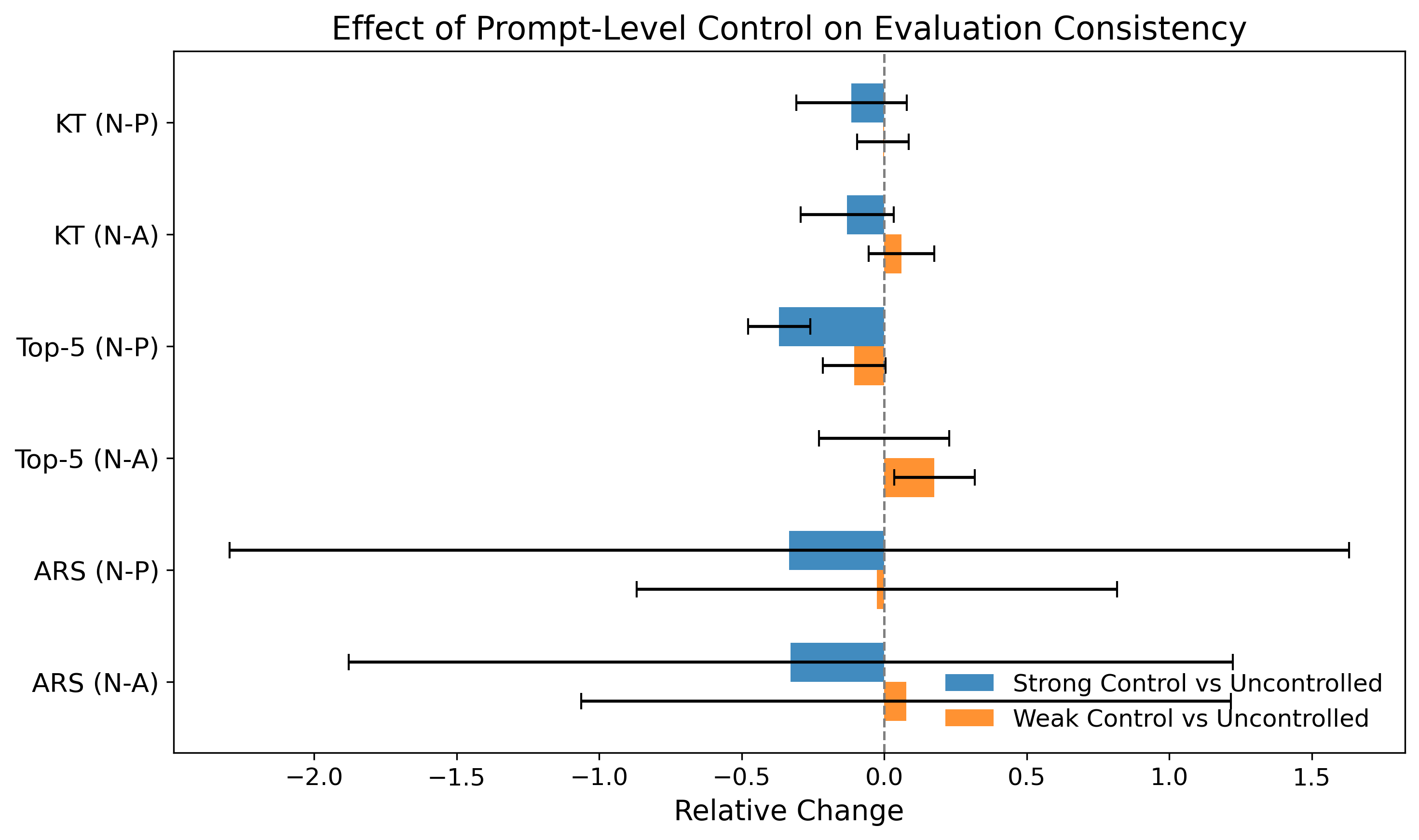}
        \caption{Gemini}
    \end{subfigure}
    \begin{subfigure}[t]{0.46\textwidth}
        \includegraphics[width=\textwidth]{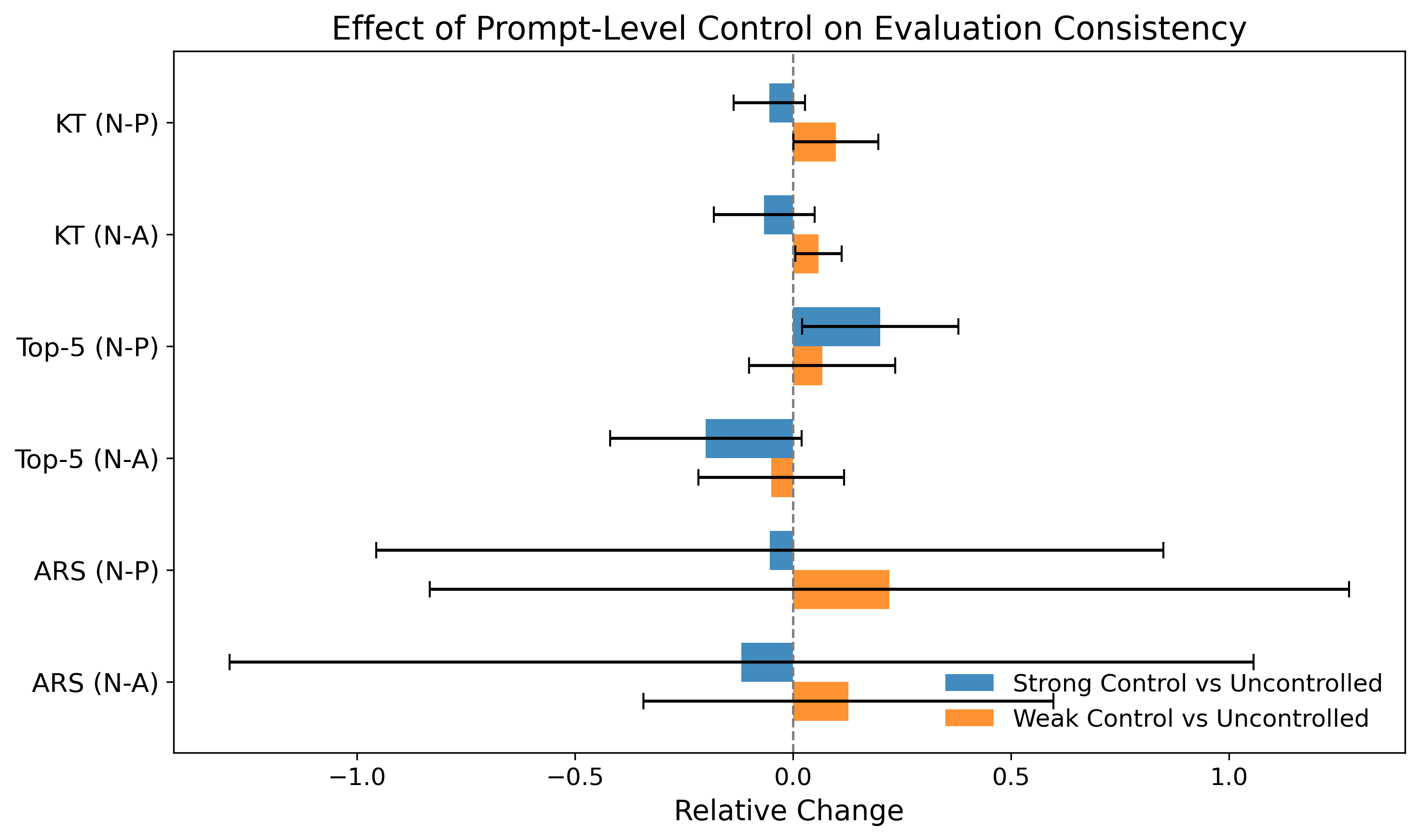}
        \caption{Claude}
    \end{subfigure}
    \begin{subfigure}[t]{0.46\textwidth}
        \includegraphics[width=\textwidth]{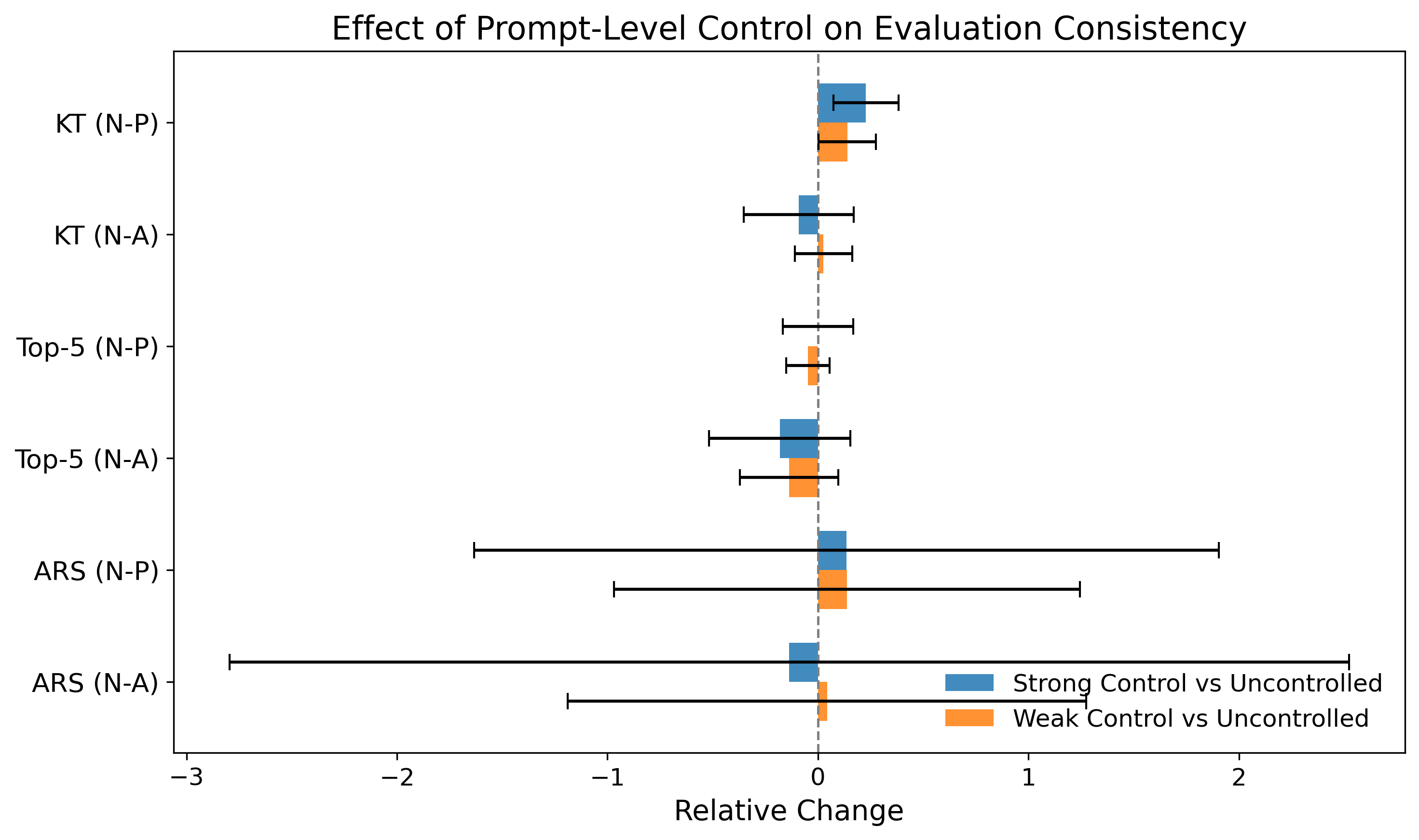}
        \caption{Kimi}
    \end{subfigure}
    \caption{Relative performance changes (delta) under different 
    prompt control strategies.}
    \label{fig:delta_control}
\end{figure*}

Figures~\ref{fig:absolute_control} and~\ref{fig:delta_control} present 
the absolute performance and relative changes across control conditions. 
The pattern is consistent: weak control improves ranking stability 
across all models, while strong control frequently degrades it. The 
delta results make this asymmetry particularly clear: weak control 
yields positive or neutral shifts in nearly all cases, whereas strong 
control introduces negative shifts in Kendall's Tau and increased ARS 
for most models and settings.

This divergence can be understood through the lens of reasoning 
flexibility. Strong control imposes explicit output constraints that 
may redirect the model's attention away from semantic comparison and 
toward satisfying surface-level formatting requirements. Weak control, 
by contrast, provides high-level guidance that aligns with the model's 
natural inference behavior, preserving its ability to perform consistent 
semantic judgments while still encouraging content-focused evaluation. 
The result is a better balance between structural adherence and ranking 
quality.

\subsection{Model-wise Analysis}

Although the overall pattern holds across models, the magnitude and 
direction of control effects vary considerably, reflecting differences 
in controllability and baseline consistency.

GPT-5 demonstrates strong and stable performance across conditions, 
benefiting moderately from weak control while showing mild degradation 
under strong control. Claude exhibits the most robust behavior overall: 
it maintains consistent performance across all control conditions and 
responds reliably to weak control without significant degradation under 
strong constraints, suggesting a well-calibrated balance between 
reasoning flexibility and instruction following. Gemini is more 
sensitive to over-constraining: while weak control offers some benefit, 
strong control frequently causes noticeable drops in ranking 
consistency. Kimi shows the highest variance and lowest overall 
consistency among the four models. Notably, in the N-P setting, strong 
control improves its Kendall's Tau from 0.468 to 0.575, an exception 
to the general trend that may reflect the utility of structural 
scaffolding for models with poor baseline consistency. Taken together, 
these results underscore that controllability is highly model-dependent, 
and that both performance and responsiveness to prompt guidance should 
be considered when selecting an LLM evaluator.

\subsection{Failure and Robustness Analysis}

Not all models are capable of reliably producing valid rankings. 
\texttt{deepseek-chat} serves as an instructive failure case, 
exhibiting two systematic failure modes that persist regardless of 
prompt control strategy.

The first is \textbf{constraint satisfaction failure}: DeepSeek 
frequently generates outputs containing missing or duplicated candidate 
IDs, violating the requirement of a strict total ordering. The second 
is \textbf{sensitivity to input ordering}: reordering the same 
candidate set can determine whether a valid ranking is produced at all, 
revealing a lack of permutation invariance that goes beyond mere 
quality degradation. Even when valid outputs are obtained, performance 
remains highly unstable across control settings and does not improve 
consistently with either weak or strong control.

These failure modes highlight that evaluator reliability encompasses 
more than ranking quality: it also requires robust adherence to 
structural constraints. The fact that prompt-level control cannot 
remediate these failures suggests that they reflect fundamental 
limitations in constrained reasoning, rather than surface-level prompt 
sensitivity. Not all LLMs are equally suited to serve as evaluators, 
and protocol compliance must be treated as a first-order criterion 
alongside performance.
\section{Conclusion}
\label{sec:conclusion}

This paper investigates the reliability of LLM-based evaluators under 
controlled stylistic variation, a dimension of robustness that has 
received little systematic attention. Our results show that while LLMs 
can reliably identify high-quality candidates, their global ranking 
consistency is substantially affected by tone, revealing a gap between 
coarse-grained relevance judgment and fine-grained ordering. Prompt-level 
control offers a practical path to mitigation, but with an important 
caveat: weak control consistently improves ranking stability across all 
tested models, whereas strong control frequently degrades it, suggesting 
that overly rigid output constraints interfere with the model's reasoning 
process rather than supporting it. Controllability itself proves to be 
highly model-dependent, and certain models fail to satisfy basic ranking 
constraints altogether, exposing limitations in constrained reasoning 
that do not surface in standard generation tasks.

Taken together, these findings suggest that semantic invariance should 
be treated as a first-order requirement when deploying LLM-based 
evaluators in consequential settings. Reliable evaluation demands 
attention not only to model capability, but also to prompt design, 
constraint structure, and protocol compliance. We hope this work 
provides a useful foundation for future research on evaluation 
robustness, fairness, and controllability.

\section*{Acknowledgment}
This work was supported by JSPS KAKENHI Grant Number JP26K21220.

\bibliographystyle{splncs04}
\bibliography{main}

@article{baysan2025llm,
  title={LLM-as-a-Judge: automated evaluation of search query parsing using large language models},
  author={Baysan, Mehmet Selman and Uysal, Serkan and {\.I}{\c{s}}lek, {\.I}rem and {\c{C}}{\i}{\u{g}} Karaman, {\c{C}}a{\u{g}}la and G{\"u}ng{\"o}r, Tunga},
  journal={Frontiers in big Data},
  volume={8},
  pages={1611389},
  year={2025},
  publisher={Frontiers Media SA}
}

@article{seo2025large,
  title={Large language models as evaluators in education: Verification of feedback consistency and accuracy},
  author={Seo, Hyein and Hwang, Taewook and Jung, Jeesu and Kang, Hyeonseok and Namgoong, Hyuk and Lee, Yohan and Jung, Sangkeun},
  journal={Applied Sciences},
  volume={15},
  number={2},
  pages={671},
  year={2025},
  publisher={MDPI}
}

@article{naser2025review,
  title={A Review of Prompt Engineering Techniques for Large Language Models},
  author={Naser, MZ},
  journal={International Journal of Human--Computer Interaction},
  pages={1--35},
  year={2025},
  publisher={Taylor \& Francis}
}

@article{lore2024strategic,
  title={Strategic behavior of large language models and the role of game structure versus contextual framing},
  author={Lor{\`e}, Nunzio and Heydari, Babak},
  journal={Scientific Reports},
  volume={14},
  number={1},
  pages={18490},
  year={2024},
  publisher={Nature Publishing Group UK London}
}

@article{wang2025can,
  title={Can llms replace human evaluators? an empirical study of llm-as-a-judge in software engineering},
  author={Wang, Ruiqi and Guo, Jiyu and Gao, Cuiyun and Fan, Guodong and Chong, Chun Yong and Xia, Xin},
  journal={Proceedings of the ACM on Software Engineering},
  volume={2},
  number={ISSTA},
  pages={1955--1977},
  year={2025},
  publisher={ACM New York, NY, USA}
}

@inproceedings{shankar2024validates,
  title={Who validates the validators? aligning llm-assisted evaluation of llm outputs with human preferences},
  author={Shankar, Shreya and Zamfirescu-Pereira, JD and Hartmann, Bj{\"o}rn and Parameswaran, Aditya and Arawjo, Ian},
  booktitle={Proceedings of the 37th Annual ACM Symposium on User Interface Software and Technology},
  pages={1--14},
  year={2024}
}

@article{li2024llms,
  title={Llms-as-judges: a comprehensive survey on llm-based evaluation methods},
  author={Li, Haitao and Dong, Qian and Chen, Junjie and Su, Huixue and Zhou, Yujia and Ai, Qingyao and Ye, Ziyi and Liu, Yiqun},
  journal={arXiv preprint arXiv:2412.05579},
  year={2024}
}

@article{abeysinghe2024challenges,
  title={The challenges of evaluating llm applications: An analysis of automated, human, and llm-based approaches},
  author={Abeysinghe, Bhashithe and Circi, Ruhan},
  journal={arXiv preprint arXiv:2406.03339},
  year={2024}
}

@article{tan2024judgebench,
  title={Judgebench: A benchmark for evaluating llm-based judges},
  author={Tan, Sijun and Zhuang, Siyuan and Montgomery, Kyle and Tang, William Y and Cuadron, Alejandro and Wang, Chenguang and Popa, Raluca Ada and Stoica, Ion},
  journal={arXiv preprint arXiv:2410.12784},
  year={2024}
}

@article{mehrabi2021survey,
  title={A survey on bias and fairness in machine learning},
  author={Mehrabi, Ninareh and Morstatter, Fred and Saxena, Nripsuta and Lerman, Kristina and Galstyan, Aram},
  journal={ACM computing surveys (CSUR)},
  volume={54},
  number={6},
  pages={1--35},
  year={2021},
  publisher={ACM New York, NY, USA}
}

@article{liu2025bridging,
  title={Bridging distribution shift and ai safety: Conceptual and methodological synergies},
  author={Liu, Chenruo and Tang, Kenan and Qin, Yao and Lei, Qi},
  journal={arXiv preprint arXiv:2505.22829},
  year={2025}
}

@inproceedings{atreja2025s,
  title={What's in a Prompt?: A Large-Scale Experiment to Assess the Impact of Prompt Design on the Compliance and Accuracy of LLM-Generated Text Annotations},
  author={Atreja, Shubham and Ashkinaze, Joshua and Li, Lingyao and Mendelsohn, Julia and Hemphill, Libby},
  booktitle={Proceedings of the International AAAI Conference on Web and Social Media},
  volume={19},
  pages={122--145},
  year={2025}
}

@inproceedings{shi2023large,
  title={Large language models can be easily distracted by irrelevant context},
  author={Shi, Freda and Chen, Xinyun and Misra, Kanishka and Scales, Nathan and Dohan, David and Chi, Ed H and Sch{\"a}rli, Nathanael and Zhou, Denny},
  booktitle={International Conference on Machine Learning},
  pages={31210--31227},
  year={2023},
  organization={PMLR}
}

\end{document}